\documentclass[letterpaper]{article} 
\usepackage{aaai2027}  
\usepackage[hyphens]{url}  
\usepackage{graphicx} 
\usepackage{natbib}  
\usepackage{caption} 
\usepackage{algorithm}
\usepackage{algorithmic}
\usepackage{algorithm}
\usepackage{algorithmic}
\usepackage{multirow}
\usepackage{booktabs}
\usepackage{amsmath}
\usepackage{subcaption}
\usepackage{amssymb}
\usepackage{xcolor}
\usepackage{adjustbox}
\usepackage{tabularx}
\usepackage{diagbox}
\usepackage[mathscr]{euscript}

\usepackage{amsmath,amssymb}
\usepackage{newfloat}
\usepackage{listings}
\DeclareCaptionStyle{ruled}{labelfont=normalfont,labelsep=colon,strut=off} 
\floatstyle{ruled}
\newfloat{listing}{tb}{lst}{}
\floatname{listing}{Listing}

\usepackage{booktabs}

\title{CalibHAI: Uncertainty-Enhanced Human-AI Aggregation with Adaptive Calibration}

\author{
    Xuehan Zhao\textsuperscript{\rm 1}, Minhui Zhang\textsuperscript{\rm 1}, Jiaqi Liu\textsuperscript{\rm 1}\thanks{Corresponding author.}, Zhiwen Yu\textsuperscript{\rm 2,1}\footnotemark[1]\\
}
\affiliations{

    \textsuperscript{\rm 1}Northwestern Polytechnical University \\
    \textsuperscript{\rm 2}Harbin Engineering University \\

    \{xuehan.zhao, zmh17\}@mail.nwpu.edu.cn, \{jqliu, zhiwenyu\}@nwpu.edu.cn
}

\begin{document}

\maketitle

\begin{abstract}
As a key form of human--AI collaboration, human--AI aggregation combines human and AI predictions to improve the reliability of final decisions.
Existing aggregation methods incorporate sample features and combine human predictions with AI predictive distributions to produce joint predictive distributions.
However, they typically represent human predictions as deterministic hard labels, causing a mismatch between the confidence and accuracy of the joint predictions.
This raises two challenges: (1) how to incorporate structured human uncertainty into aggregation, and (2) how to adaptively calibrate human--AI joint predictions across samples.
To address these challenges, we propose CalibHAI, a calibrated human--AI aggregation framework that reduces calibration error through a novel aggregation module that leverages category-level human uncertainty.
It further improves confidence calibration by rescaling the aggregated logits using an instance-dependent temperature constrained within a fixed range.
Experiments on five classification datasets with real human annotations and one multimodal dataset with newly collected annotations show that, compared with advanced human--AI aggregation methods, CalibHAI consistently achieves higher accuracy and reduces expected calibration error by 22.0\% on average. 
\end{abstract}

\begin{links}
    \link{Code}{https://github.com/mercyzi/CalibHAI.git}
\end{links}

\section{Introduction}

With recent advances in artificial intelligence (AI), human--AI systems have increasingly been studied not only as AI predictive models enhanced by human input but also as collaborative decision-making systems.
Several frameworks have been proposed to characterize the collaborative decision-making systems, including human--machine computing~\cite{yu2021human,wang2024hmos} and hybrid collective intelligence~\cite{peeters2021hybrid}, with applications in medical diagnosis~\cite{liu2025hierarchical}, code translation~\cite{liu2024hmcodetrans}, and federated learning~\cite{cai2026cofl}.
Across these perspectives, the central premise is that humans and AI may possess complementary strengths: AI models can provide stable probabilistic predictions, whereas humans may exhibit error patterns that differ from those of AI~\cite{steyvers2022bayesian,liu2025human}.
This complementarity has motivated research on human--AI collaborative classification, which aims to construct a final decision from both human and AI predictions.
\begin{figure}[t]
    \centering
    \includegraphics[width=0.99\linewidth]{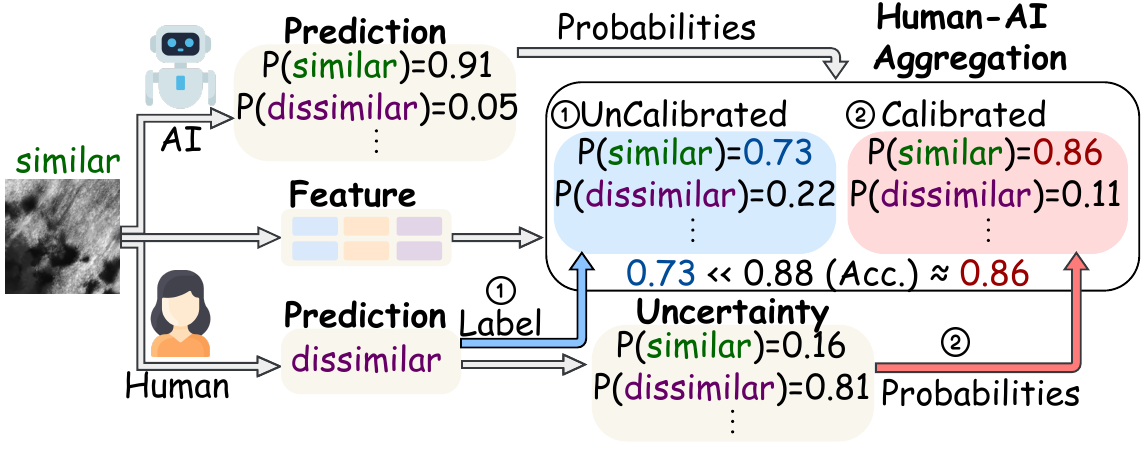}
\caption{
A mice bone example of human--AI aggregation.
Here, \emph{similar} and \emph{dissimilar} denote the two classes.
}
    \label{fig:intro_example}
\end{figure}

Beyond AI-assisted classification, where humans retain final decision authority~\cite{tschandl2020human}, existing human--AI collaborative classification methods mainly follow two paradigms: delegation and aggregation.
Delegation methods select either the human or the AI as the final decision maker for each instance~\cite{verma2022calibrated,cao2023defense,wei2024exploiting,zhao2024haiformer}.
Aggregation methods combine human and AI predictions to produce a joint decision~\cite{kerrigan2021combining,hemmer2022forming,zhang2024learning,zhao2025activehai,zhang2026coverage}.
Compared with delegation, aggregation can directly integrate the complementary predictions of humans and AI models, thereby achieving higher accuracy.

However, reliable human--AI aggregation requires not only accurate predictions but also well-calibrated confidence estimates.
Confidence calibration~\cite{guo2017calibration} is crucial in high-stakes applications such as medical diagnosis, where the confidence of an aggregated prediction should reflect its likelihood of being correct and help determine whether the resulting decision can be trusted.
Early aggregation methods~\cite{kerrigan2021combining,gupta2023take} rely on class-level confusion matrices and therefore fail to capture fine-grained variations across individual samples.
Recent methods~\cite{zhao2025activehai,zhang2026coverage} incorporate sample features to enable instance-specific aggregation.
However, as illustrated in Figure~\ref{fig:intro_example}, these methods typically combine human hard labels directly with AI predictive probabilities and sample features.
Such hard-label representations ignore the inherent class-wise uncertainty in human decisions, resulting in a mismatch between confidence and accuracy and potentially degrading aggregation accuracy.

Moreover, existing methods consider only the aggregation stage, leaving the resulting human--AI joint probability distributions uncalibrated.
We therefore formulate human--AI aggregation as two consecutive stages: aggregation first produces a joint probability distribution, and calibration subsequently refines this distribution so that its confidence better reflects its likelihood of being correct.
Although post-hoc calibration has been extensively studied for AI-only predictors, to the best of our knowledge, the calibration of human--AI joint probability distributions remains unexplored.

To achieve an accurate and well-calibrated human--AI aggregation, we address two key challenges.
First, since human hard labels can lead to substantial calibration errors, \emph{how can we incorporate human uncertainty into the aggregation stage to improve the calibration of joint predictions?}
Second, since the confidence--accuracy gap of joint predictions varies across samples, \emph{how can we perform adaptive post-hoc calibration of joint predictions in the calibration stage?} 
To address these challenges, we propose two solutions.
(i) For the first challenge, we propose a human uncertainty-enhanced aggregation module.
This module uses human category-level uncertainty distributions derived from an empirical confusion matrix, combines the AI predictive distribution and the human uncertainty distribution in log-probability space, and further incorporates input features to perform instance-specific correction.
(ii) For the second challenge, we introduce an adaptive calibration module.
This module is applied after aggregation and uses an instance-dependent temperature constrained within a fixed range to rescale the aggregated logits, thereby improving confidence calibration.

In this paper, we propose CalibHAI, a calibrated human--AI collaborative classification framework with adaptive aggregation.
First, we construct a smoothed category-level human uncertainty distribution from human predictions and ground-truth labels, replacing deterministic human labels with probabilistic representations.
Second, we design an uncertainty-enhanced aggregation module that integrates AI predictive distributions, human uncertainty distributions, and sample-specific feature corrections.
Finally, we develop an adaptive calibration module that calibrates the human--AI joint predictive distribution through instance-dependent temperature scaling.
Our main contributions are as follows:
\begin{itemize}
\item \textbf{Uncertainty-Enhanced Aggregation}: We propose a human uncertainty-enhanced aggregation method that converts human label predictions into category uncertainty distributions and fuses them with AI probabilities.
\item \textbf{Adaptive Calibration}: We propose an adaptive calibration module that rescales aggregated joint logits with instance-dependent temperature scaling, improving confidence calibration after human--AI aggregation.
\item \textbf{Experimental Study}: Experiments on six real classification datasets show that CalibHAI consistently improves both accuracy and expected calibration error over advanced human--AI collaborative classification methods.
\end{itemize}

\section{Related Work}

\subsection{Human-AI Collaborative Classification}

Many studies on human--AI collaborative classification focus on AI-assisted human decision-making, where a AI system provides predictions, explanations, or confidence scores, and the human makes the final decision~\cite{bansal2021most,rastogi2022deciding,cao2022understanding,buccinca2021trust,zhang2020effect,li2023modeling}. 
However, this paradigm may lead to over-reliance or under-reliance on AI advice and does not always improve performance over the best individual agent~\cite{steyvers2024three,vaccaro2024combinations}. 

Recent human--AI collaborative classification methods mainly follow two paradigms: delegation and aggregation. 
Delegation methods assign each instance to either the human or the AI, depending on which agent is expected to be more reliable~\cite{mozannar2020consistent,dvijotham2023enhancing,hemmer2023learning,verma2023learning,mozannar2023should,alves2024costsensitive,mao2024principled,NEURIPS2024_86a11cc0,nguyen2025probabilistic,zhao2024hadt,zhang2026taskhai}. 
In contrast, aggregation methods combine human and AI predictions into a final decision, and therefore have the potential to exploit complementary information from both agents~\cite{kerrigan2021combining,steyvers2022bayesian,hemmer2022forming,gupta2023take,zou2024balancing,zhang2024learning,zhao2025activehai,zhang2026centaurmd,zhang2026coverage,zhang2026trihai}. 
However, most existing aggregation methods primarily focus on improving classification accuracy, while the calibration of the resulting joint predictive distribution remains largely underexplored.

\subsection{Calibration in Human--AI Collaboration}

Confidence calibration is essential for reliable human--AI collaboration: the confidence assigned to a prediction should reflect its empirical likelihood of being correct.
In AI-assisted human decision-making, calibrated AI confidence helps humans determine when to trust or override AI recommendations~\cite{zhang2020effect,bansal2021most,rastogi2022deciding,cao2022understanding}.
In human--AI delegation, deferral calibration further enables systems to estimate the reliability of human and AI decision makers on deferred instances, allowing each sample to be assigned to the more suitable decision maker~\cite{verma2022calibrated,dvijotham2023enhancing,nguyen2025probabilistic}.

Unlike delegation methods, which select a single decision maker for each instance, human--AI aggregation combines human and AI predictions to produce a joint predictive distribution.
However, existing aggregation methods~\cite{kerrigan2021combining,steyvers2022bayesian,singh2023subset} mainly calibrate AI predictive probabilities and do not explicitly ensure that the resulting human--AI joint distribution is well calibrated.
This limitation is important because aggregation methods may achieve high predictive accuracy while remaining overconfident or underconfident.
In high-stakes domains such as healthcare, misleading confidence estimates can undermine decision reliability even when the final predictions are frequently correct.

\begin{figure*}[t]
    \centering
    \includegraphics[width=\linewidth]{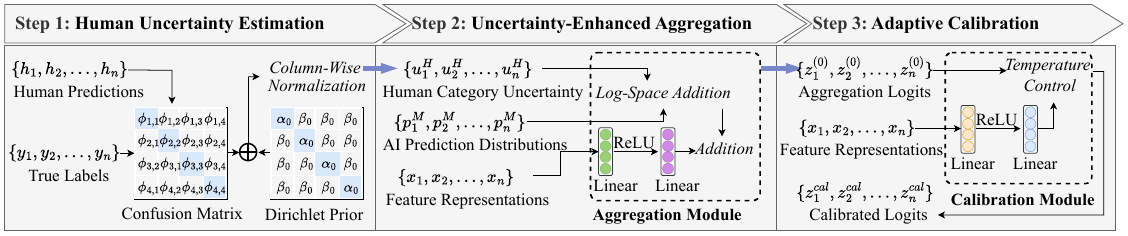}
    \caption{Detailed overview of our uncertainty-enhanced human-AI aggregation framework with adaptive calibration.}
    \label{fig:framework}
\end{figure*}

\section{Problem Formulation}

We study a $K$-class classification problem with label space $\mathcal{Y}=\{1,\ldots,K\}$. 
For each instance, we assume access to both an AI soft-label prediction and a human hard-label prediction. 
Following general human-AI aggregation settings~\cite{kerrigan2021combining,zhao2025activehai} that emphasize complementarity between humans and AI models, the AI model provides a full probability distribution over classes, whereas the human prediction is observed as a single class label. 
Formally, the training dataset is
\begin{equation} 
\mathcal{D}=\{(x_i,y_i,h_i,p_i^{M})\}_{i=1}^{n}, 
\end{equation} 
where $n$ is the number of instances, $x_i\in\mathcal{X}$ is the input feature representation, $y_i\in\mathcal{Y}$ is the ground-truth label, $h_i\in\mathcal{Y}$ is the human prediction, and $p_i^{M}\in\Delta(\mathcal{Y})$ is the AI predictive distribution. Here, $\Delta(\mathcal{Y})= \left\{ p\in\mathbb{R}_{\geq 0}^{K} \,\middle|\, \sum_{k=1}^{K}p_k=1 \right\}$ denotes the set of normalized probability distributions over the finite label space $\mathcal{Y}$.

Unlike human-AI delegation methods that choose either the AI model or the human as the final decision maker, our goal is to construct a joint probabilistic decision by integrating the AI predictive distribution $p^{M}$ with the human hard-label prediction $h$. Specifically, we learn a human-AI joint predictive distribution
\begin{equation}
q_{\theta}(\cdot\mid x,h,p^{M})\in\Delta(\mathcal{Y}),
\end{equation}
which maps the input representation, the human prediction, and the AI predictive distribution to a categorical distribution over $\mathcal{Y}$ through a neural network parameterized by $\theta$. 

Beyond classification accuracy, reliable human-AI collaboration requires calibrated joint predictions whose confidence faithfully reflects the likelihood of correctness. Let
\begin{equation}
\begin{aligned}
\hat{Y}_{\theta}
&=
\arg\max_{y\in\mathcal{Y}}
q_{\theta}(y\mid x,h,p^{M}), \\
C_{\theta}
&=
\max_{y\in\mathcal{Y}}
q_{\theta}(y\mid x,h,p^{M})
\end{aligned}
\end{equation}
denote the predicted class and its associated confidence, respectively. A calibrated joint predictor should satisfy
\begin{equation}
\mathbb{P}(Y=\hat{Y}_{\theta}\mid C_{\theta}=c)=c,
\quad \forall c\in[0,1].
\end{equation}
Therefore, our objective is to learn a human-AI joint predictive distribution that is both accurate and well calibrated.

\section{Approach}
\label{sec:approach}

As shown in Figure~\ref{fig:framework}, we propose an uncertainty-enhanced human--AI aggregation framework with adaptive calibration.
First, we estimate category-level human uncertainty from a confusion matrix constructed using human predictions and ground-truth labels.
Second, we introduce an uncertainty-enhanced aggregation module to generate a human--AI joint predictive distribution.
Third, we calibrate the resulting joint predictive distribution using an adaptive calibration module.

\subsection{Human Uncertainty Estimation}

In learning from crowds, human prediction errors are commonly modeled as structured and class-dependent rather than as unstructured random noise~\cite{raykar2010learning,rodrigues2018deep}.
The uncertainty associated with a human prediction therefore depends on the predicted class and reflects systematic confusions between predicted and true classes.
For example, when a human predicts cat, the true class may be cat or a visually similar class, such as dog or tiger.
Based on this observation, we estimate the conditional distribution of true classes given a human prediction from the training set, and use it as a probabilistic representation instead of a deterministic hard label.
Specifically, we construct a human confusion-count matrix $\phi\in\mathbb{N}^{K\times K}$:
\begin{equation}
\phi_{y,h}
=
\sum_{i=1}^{n}
\mathbf{1}(y_i=y,\ h_i=h),
\label{eq:human-confusion-count}
\end{equation}
where $\phi_{y,h}$ counts the number of training instances with true label $y$ and human prediction $h$.
Each column of $\phi$ therefore captures the empirical distribution of true labels associated with a given human-predicted class.

Directly normalizing $\phi$ may be unreliable when some classes are rarely predicted by humans.
Following~\cite{kerrigan2021combining}, we apply Dirichlet smoothing with a target diagonal accuracy of $0.75$ and a prior strength of $1$.
Starting with an off-diagonal concentration of $0.1$, we define the prior matrix $A\in\mathbb{R}_{+}^{K\times K}$ as
\begin{equation}
A_{y,h}
=
\begin{cases}
1+0.1(K-1)\dfrac{0.75}{1-0.75}, & y=h,\\
1+0.1, & y\neq h,
\end{cases}
\label{eq:dirichlet-prior}
\end{equation}
which yields diagonal entries of $1+0.3(K-1)$ and off-diagonal entries of $1.1$, thereby introducing a diagonal preference into the smoothed confusion matrix.

We then normalize each column to obtain the human uncertainty distribution conditioned on prediction $h$:
\begin{equation}
\widehat{U}^{H}(y\mid h)
=
\frac{\phi_{y,h}+A_{y,h}}
{\sum_{c=1}^{K}\left(\phi_{c,h}+A_{c,h}\right)}.
\label{eq:human-category-uncertainty}
\end{equation}
For an instance with human prediction $h_i$, its human uncertainty distribution is
\begin{equation}
u_i^{H}(y)
=
\widehat{U}^{H}(y\mid h_i).
\label{eq:human-uncertainty-column}
\end{equation}
This converts each human hard label into a smoothed, class-dependent uncertainty distribution.

\subsection{Uncertainty-Enhanced Aggregation}

After converting the human prediction into a smoothed human-category uncertainty distribution \(u_i^{H}\), we aggregate it with the AI predictive distribution \(p_i^{M}\) to obtain an uncalibrated human--AI joint predictive distribution.
We first combine the two distributions in log-probability space:
\begin{equation}
s_i^{HM}
=
\log p_i^{M}
+
\log u_i^{H},
\label{eq:human-AI-log-score}
\end{equation}
where the logarithm is applied element-wise and \(s_i^{HM}\in\mathbb{R}^{K}\) denotes the initial human--AI log-score for sample \(i\).
This operation combines the predictive evidence from the AI model with the category-level uncertainty associated with the human prediction.

However, the reliability of a human prediction may vary across samples, even when the predicted class is the same.
For example, when a human predicts an image as \textit{cat}, \(u_i^{H}\) captures the average confusion pattern associated with this prediction but does not distinguish between an easy frontal image and a heavily occluded image.
To capture such instance-dependent variation, we introduce a feature-based correction network \(f_{\theta_1}\), which maps the input representation \(x_i\) to a class-wise adjustment vector.

The uncalibrated human--AI aggregation logits are defined as
\begin{equation}
z_i^{(0)}
=
s_i^{HM}
+
f_{\theta_1}(x_i),
\label{eq:fusion-logit}
\end{equation}
where \(z_i^{(0)}\in\mathbb{R}^{K}\).
The correction term \(f_{\theta_1}(x_i)\) adaptively adjusts the category-level human uncertainty using sample-specific information.
In our implementation, \(f_{\theta_1}\) is a two-layer multilayer perceptron:
\begin{equation}
f_{\theta_1}(x_i)
=
W_2
\operatorname{ReLU}
\left(
W_1x_i+b_1
\right)
+b_2,
\label{eq:fusion-network}
\end{equation}
where \(\theta_1=\{W_1,b_1,W_2,b_2\}\) denotes the trainable parameters of the aggregation network.

We then apply the softmax function to obtain the uncalibrated human--AI joint predictive distribution:
\begin{equation}
q_{\theta_1}^{(0)}
\left(
y \mid x_i,h_i,p_i^{M}
\right)
=
\frac{
\exp\left(z_{i,y}^{(0)}\right)
}{
\sum_{k=1}^{K}
\exp\left(z_{i,k}^{(0)}\right)
},
\label{eq:uncalibrated-distribution}
\end{equation}
where \(z_{i,k}^{(0)}\) denotes the \(k\)-th component of \(z_i^{(0)}\).

The aggregation module is trained by minimizing the cross-entropy loss over the training set:
\begin{equation}
\mathcal{L}_{\mathrm{agg}}(\theta_1)
=
-\frac{1}{n}
\sum_{i=1}^{n}
\log
q_{\theta_1}^{(0)}
\left(
y_i \mid x_i,h_i,p_i^{M}
\right).
\label{eq:aggregation-loss}
\end{equation}
This objective encourages the aggregation module to learn instance-dependent corrections that complement the category-level human uncertainty distribution.

\subsection{Adaptive Calibration}

Although the human--AI joint predictive distribution integrates the AI prediction \(p_i^{M}\), the human uncertainty distribution \(u_i^{H}\), and the sample-specific correction \(f_{\theta_1}(x_i)\), it may remain miscalibrated.
We therefore introduce an adaptive calibration module that calibrates the uncalibrated aggregation logits \(z_i^{(0)}\).

Specifically, the calibration module predicts an instance-dependent temperature from the input representation.
For each sample \(i\), the adaptive temperature is defined as
\begin{equation}
T_{\theta_2}(x_i)
=
T_{\min}
+
T_{\mathrm{len}}
\cdot
\sigma
\left(
g_{\theta_2}(x_i)
\right),
\label{eq:adaptive-temperature}
\end{equation}
where \(g_{\theta_2}:\mathbb{R}^{d}\rightarrow\mathbb{R}\) is a feature-based calibration network, \(\theta_2\) denotes its trainable parameters, and \(\sigma(\cdot)\) is the sigmoid function.
The hyperparameters \(T_{\min}>0\) and \(T_{\mathrm{len}}>0\) specify the lower bound and range length of the temperature, respectively.
This parameterization constrains \(T_{\theta_2}(x_i)\) to the interval
\(
\left[T_{\min},\,T_{\min}+T_{\mathrm{len}}\right].
\)

Given the uncalibrated aggregation logits \(z_i^{(0)}\), the calibrated logits \(z_i^{\mathrm{cal}}\in\mathbb{R}^{K}\) are defined as
\begin{equation}
z_i^{\mathrm{cal}}
=
\frac{z_i^{(0)}}{T_{\theta_2}(x_i)}.
\label{eq:calibrated-logit-vector}
\end{equation}
The adaptive temperature controls the sharpness of the joint predictive distribution: a larger temperature produces a softer distribution, whereas a smaller temperature produces a sharper one.

The final calibrated human--AI joint predictive distribution is obtained by applying softmax to the calibrated logits:
\begin{equation}
q_{\Theta}
\left(
y \mid x_i,h_i,p_i^{M}
\right)
=
\frac{
\exp\left(z_{i,y}^{\mathrm{cal}}\right)
}{
\sum_{k=1}^{K}
\exp\left(z_{i,k}^{\mathrm{cal}}\right)
},
\label{eq:final-calibrated-distribution}
\end{equation}
where \(z_{i,k}^{\mathrm{cal}}\) denotes the \(k\)-th component of \(z_i^{\mathrm{cal}}\), and \(\Theta=\{\theta_1,\theta_2\}\) denotes the parameters of the complete model.

The calibration module is trained after the aggregation module.
Specifically, we fix the aggregation parameters \(\theta_1\) and optimize \(\theta_2\) on the training set
by minimizing the negative log-likelihood:
\begin{equation}
\mathcal{L}_{\mathrm{cal}}(\theta_2)
=
-\frac{1}{n_{\mathrm{cal}}}
\sum_{i=1}^{n_{\mathrm{cal}}}
\log
q_{\Theta}
\left(
y_i \mid x_i,h_i,p_i^{M}
\right).
\label{eq:calibration-loss}
\end{equation}
This second-stage optimization preserves the learned aggregation function while improving the calibration of the resulting human--AI joint predictive distribution.

\begin{table*}[t]
    \fontsize{9}{10pt}\selectfont
    \begin{center}
    \begin{tabularx}{0.99\linewidth}{l *6{>{\centering\arraybackslash}X}}
    \toprule
    Dataset & Train & Val. & Test & \# Classes & Modality & \#Versions \\
    \midrule 
    ImageNet-16H \cite{steyvers2022bayesian} & 720 & 240 & 240 & 16 & Image & 4 \\
    MiceBone \cite{schmarje2022data} & 4,344 & 1,448 & 1,448 & 3 & Image & 1 \\
    CIFAR-100N \cite{wei2022learning}  & 12,000 & 4,000 & 4,000 & 100 & Image & 1 \\
    CIFAR-10N \cite{wei2022learning}  & 12,000 & 4,000 & 4,000 & 10 & Image & 1 \\
    GoEmotions \cite{demszky2020goemotions}  & 3,312 & 1,105 & 1,105 & 10 & Text & 1 \\
    CH-SIMS \cite{yu2020ch}  & 1,528 & 385 & 368 & 3 & Video\&Audio\&Text & 1 \\
    \bottomrule
    \end{tabularx}
    \end{center}
    \caption{Statistics of the experimental classification datasets. Train, Val., and Test denote the numbers of samples used in our experiments. \#Versions denotes the number of data input versions used for each dataset.}
    \label{tab:data}
\end{table*}

\section{Experiments}

\subsection{Experimental Settings}
\noindent \textbf{Datasets.}
We evaluate our method on six datasets: ImageNet-16H \cite{steyvers2022bayesian}, MiceBone \cite{schmarje2022data}, CIFAR-100N \cite{wei2022learning}, CIFAR-10N \cite{wei2022learning}, GoEmotions \cite{demszky2020goemotions}, and CH-SIMS \cite{yu2020ch}. 
Each dataset contains input samples, ground-truth labels, and human-provided predictions, where the human predictions may differ from the ground truth. 
Table~\ref{tab:data} summarizes the dataset statistics used in our experiments.

For ImageNet-16H, the human-provided predictions are annotations collected from 145 human participants on a 16-class subset of ImageNet \cite{russakovsky2015imagenet}. 
Following the dataset construction protocol, images are corrupted by phase noise with varying noise strengths, where the noise parameter is uniformly sampled from $[-\omega,\omega]$. 
We consider four noise levels, $\omega \in \{80,95,110,125\}$, and treat them as four distinct versions of ImageNet-16H.

For MiceBone, we use annotations from the annotator with ID \texttt{INVALID47}, who labeled all 7,240 microscopy images, as the human-provided predictions.

For CIFAR-100N and CIFAR-10N, we use the human noisy labels released with the datasets. 
In CIFAR-100N, each training image was assigned to one worker, who first selected the superclass and then chose the fine-grained class label. 
In CIFAR-10N, each training image was labeled by multiple independent workers. We use the resulting noisy human annotations as the human-provided predictions.

For GoEmotions, which contains multiple annotations for Reddit comments, we follow \cite{cresswell2024conformal} and select the ten most frequent emotion categories. 
We use the labels from the annotator who provided the largest number of annotations as the human-provided predictions.

For CH-SIMS, a multimodal sentiment analysis dataset, the ground-truth sentiment label of each video clip is obtained by averaging annotations from five annotators. 
Since the dataset does not provide individual human annotations for our setting, we additionally recruited three volunteer annotators to provide human predictions, each of whom annotated the entire dataset.

\noindent \textbf{Baselines.}
We compare the proposed CalibHAI with single-agent baselines, including the standalone AI classifier and the standalone human expert, as well as two representative human-AI collaboration paradigms: human-AI delegation and human-AI aggregation.
For human-AI delegation, we consider three state-of-the-art (SOTA) methods: One-vs-All (OVA)~\cite{verma2022calibrated}, Asymmetric SoftMax (A-SM)~\cite{cao2023defense}, and Dependent Cross-Entropy (DCE)~\cite{wei2024exploiting}.
For human-AI aggregation, we consider five SOTA methods: AI Probs. \& Human Labels (P+L)~\cite{kerrigan2021combining}, Classifier \& Expert Team (C\&E-Team)~\cite{hemmer2022forming}, LECODU~\cite{zhang2024learning}, ActiveHAI~\cite{zhao2025activehai}, and CL2DC~\cite{zhang2026coverage}.
For a fair comparison, all methods are evaluated using the same AI models and the same set of human-provided predictions.

\noindent \textbf{Metrics.}
We mainly use two metrics: classification accuracy and expected calibration error (ECE). 
Classification accuracy measures the final predictive performance, whereas ECE evaluates the calibration of the predicted confidence scores. 
For each sample $i$, let $\hat{y}_i=\arg\max_k q_{i}(k)$ and $c_i=\max_k q_{i}(k)$ denote the predicted label and confidence, respectively. Given $B$ confidence bins $\{\mathcal{B}_b\}_{b=1}^{B}$, where $\mathcal{B}_b=\{i:\frac{b-1}{B}<c_i\leq\frac{b}{B}\}$, ECE is defined as
\begin{equation}
\mathrm{ECE}
=
\sum_{b=1}^{B}
\frac{|\mathcal{B}_b|}{n}
\left|
\mathrm{acc}(\mathcal{B}_b)
-
\mathrm{conf}(\mathcal{B}_b)
\right|,
\end{equation}
where $\mathrm{acc}(\mathcal{B}_b)$ denotes the empirical accuracy and $\mathrm{conf}(\mathcal{B}_b)$ denotes the average confidence of the samples in bin $\mathcal{B}_b$. In our experiments, we use $B=15$ equally spaced bins.

\begin{table*}[!htb]
\centering
\begin{adjustbox}{max width=1\linewidth}

\begin{tabular}{llccccccccccc}
\toprule
\multirow{2}{*}{Method}  & \multicolumn{2}{c}{ImageNet-16H ($\omega=125$)} & \multicolumn{2}{c}{ImageNet-16H ($\omega=110$)} & \multicolumn{2}{c}{ImageNet-16H ($\omega=95$)} & \multicolumn{2}{c}{ImageNet-16H ($\omega=80$)}\\
\cmidrule(l){2-3}\cmidrule(l){4-5}\cmidrule(l){6-7}\cmidrule(l){8-9}
 & Accuracy (\%)$\uparrow$ & ECE (\%)$\downarrow$ & Accuracy (\%)$\uparrow$ & ECE (\%)$\downarrow$ & Accuracy (\%)$\uparrow$ & ECE (\%)$\downarrow$ & Accuracy (\%)$\uparrow$ & ECE (\%)$\downarrow$ \\

\midrule
 Human & 59.72 ($\pm$3.30) & --- & 77.64 ($\pm$2.02) & --- & 85.90 ($\pm$1.84) & --- & 89.74 ($\pm$1.75) & --- \\
 AI & 64.21 ($\pm$4.95) & --- & 74.88 ($\pm$4.40) & --- & 80.05 ($\pm$3.57) & --- & 82.85 ($\pm$3.41) & --- \\
 \midrule
 \multicolumn{9}{l}{\it{Human-AI Delegation}} \\
  OVA$_{ICML 2022}$ & 65.08 ($\pm$3.85) & --- & 78.63 ($\pm$2.29) & --- & 85.96 ($\pm$1.86) & --- &89.54 ($\pm$1.76) &---\\
 A-SM$_{NeurIPS 2023}$ & 66.64 ($\pm$3.88) & --- & 79.44 ($\pm$2.55) & --- &86.44 ($\pm$1.94) & --- &89.58 ($\pm$1.80) & ---\\
 DCE$_{ICML 2024}$ & 67.03 ($\pm$6.98) & --- & 79.80 ($\pm$2.39) & --- & 86.70 ($\pm$1.96) & ---  &90.06 ($\pm$1.69) & ---\\
  \midrule
 \multicolumn{9}{l}{\it{Human-AI Aggregation}} \\

 P+L$_{NeurIPS 2021}$ & 71.25 ($\pm$3.74) & 9.05 ($\pm$2.17) & 83.83 ($\pm$2.15) & 6.03 ($\pm$1.34) &89.45 ($\pm$1.66) & 4.68 ($\pm$1.02) &92.24 ($\pm$1.45) & 3.93 ($\pm$1.04)\\

 C\&E-Team$_{IJCAI 2022}$ & 67.91 ($\pm$3.82) & 7.48 ($\pm$2.30) & 80.38 ($\pm$2.64) & 6.68 ($\pm$1.86) &87.23 ($\pm$1.83) & 5.65 ($\pm$1.76) &90.37 ($\pm$1.67) & 4.90 ($\pm$1.51)\\
 LECODU$_{ECCV 2024}$  & 70.80 ($\pm$4.11) & 9.09 ($\pm$2.08) & 82.08 ($\pm$2.33) & 9.73 ($\pm$7.65) &88.15 ($\pm$2.15) & 16.60 ($\pm$21.28) &90.94 ($\pm$1.77) & 30.45 ($\pm$31.82)\\
 ActiveHAI$_{IJCAI 2025}$ & 71.33 ($\pm$4.01) & 10.66 ($\pm$2.78) & 81.12 ($\pm$2.81) & 7.65 ($\pm$2.01) &85.89 ($\pm$2.48) & 6.54 ($\pm$1.87) &88.47 ($\pm$2.27) & 5.67 ($\pm$1.44)\\
 CL2DC$_{AAAI 2026}$ & 71.48 ($\pm$3.82) & 8.26 ($\pm$2.75) & 82.69 ($\pm$2.39) & 8.47 ($\pm$7.47) &88.54 ($\pm$1.94) & 10.63 ($\pm$14.04) & 91.06 ($\pm$1.92) & 22.70 ($\pm$29.48)\\
 \textbf{CalibHAI (Ours)}  & $\textbf{74.98}$ ($\pm$4.08) & $\textbf{6.61}$ ($\pm$1.44) & $\textbf{85.51}$ ($\pm$2.27) & $\textbf{5.09}$ ($\pm$1.19) 
 & $\textbf{90.64}$ ($\pm$1.63) & $\textbf{4.15}$ ($\pm$0.87) & $\textbf{92.97}$ ($\pm$1.59) & $\textbf{3.54}$ ($\pm$0.88)\\
\midrule
 w/o Uncertainty Enhancement & 70.77 ($\pm$4.26) & 8.81 ($\pm$2.17) & 83.94 ($\pm$2.08) & 5.66 ($\pm$1.22) & 90.26 ($\pm$1.77) & 4.41 ($\pm$1.06) &92.86 ($\pm$1.54) & 3.60 ($\pm$0.86)\\
 w/o Adaptive Calibration & 74.98 ($\pm$4.08) & 7.32 ($\pm$1.67) & 85.51 ($\pm$2.27) & 5.55 ($\pm$1.25) &90.64 ($\pm$1.63) & 4.40 ($\pm$1.13) &92.97 ($\pm$1.59) & 3.85 ($\pm$0.97)\\

 \bottomrule
\end{tabular}
\end{adjustbox}
\caption{Classification accuracy and expected calibration error (ECE) of standalone human expert, standalone AI classifier, human-AI delegation, and human-AI aggregation methods on the ImageNet-16H dataset.}
\label{tab:imagenet16h_results}
\end{table*}

\begin{table*}[!htb]
\centering
\begin{adjustbox}{max width=1\linewidth}
\begin{tabular}{llccccccccccc}
\toprule
\multirow{2}{*}{Method}  & \multicolumn{2}{c}{MiceBone} & \multicolumn{2}{c}{CIFAR-100N} & \multicolumn{2}{c}{CIFAR-10N} & \multicolumn{2}{c}{GoEmotions}\\
\cmidrule(l){2-3}\cmidrule(l){4-5}\cmidrule(l){6-7}\cmidrule(l){8-9}
 & Accuracy (\%)$\uparrow$ & ECE (\%)$\downarrow$ & Accuracy (\%)$\uparrow$ & ECE (\%)$\downarrow$ & Accuracy (\%)$\uparrow$ & ECE (\%)$\downarrow$ & Accuracy (\%)$\uparrow$ & ECE (\%)$\downarrow$ \\

\midrule
 Human & 83.09 ($\pm$0.50) & --- & 59.58 ($\pm$0.83) & --- & 83.13 ($\pm$0.39) & --- & 72.14 ($\pm$0.83) & --- \\
 AI & 81.35 ($\pm$1.85) & --- & 66.17 ($\pm$0.60) & --- & 90.56 ($\pm$0.68) & --- & 77.27 ($\pm$0.67) & --- \\
 \midrule
 \multicolumn{9}{l}{\it{Human-AI Delegation}} \\
 OVA$_{ICML 2022}$ & 83.12 ($\pm$1.53) & --- & 72.08 ($\pm$0.84) & --- & 94.66 ($\pm$0.13) & --- &81.43 ($\pm$0.56) & ---\\
 A-SM$_{NeurIPS 2023}$ & 83.14 ($\pm$1.72) & --- & 71.29 ($\pm$1.03) & --- & 91.16 ($\pm$2.40) & --- &81.12 ($\pm$0.95) & --- \\
 DCE$_{ICML 2024}$ & 84.10 ($\pm$1.58) & ---  & 70.96 ($\pm$0.90) & --- & 94.37 ($\pm$0.33) & --- &81.52 ($\pm$1.07) &---\\
 \midrule
 \multicolumn{9}{l}{\it{Human-AI Aggregation}} \\

 P+L$_{NeurIPS 2021}$ & 86.96 ($\pm$0.30) & 5.77 ($\pm$0.63) & 76.02 ($\pm$0.32) & 11.52 ($\pm$0.56) &95.39 ($\pm$0.61) & 1.56 ($\pm$0.35) &79.51 ($\pm$0.57) & 6.46 ($\pm$0.74)\\

 C\&E-Team$_{IJCAI 2022}$ & 85.75 ($\pm$1.11) & 2.58 ($\pm$0.46) & 73.42 ($\pm$0.51) & 4.40 ($\pm$1.17) &94.30 ($\pm$0.50) & 1.08 ($\pm$0.28) &80.81 ($\pm$0.45) & 9.54 ($\pm$2.53)\\
 LECODU$_{ECCV 2024}$  & 87.69 ($\pm$0.94) & 6.36 ($\pm$5.98) & 76.34 ($\pm$0.49) & 3.45 ($\pm$3.72) &94.63 ($\pm$0.44) & 22.10 ($\pm$11.64) &81.03 ($\pm$0.57) & 3.44 ($\pm$0.83)\\
 ActiveHAI$_{IJCAI 2025}$ & 87.93 ($\pm$0.40) & 9.28 ($\pm$1.00) & 78.42 ($\pm$0.40) & 12.34 ($\pm$1.08) &96.03 ($\pm$0.29) & 2.12 ($\pm$0.23) &81.67 ($\pm$0.45) & 14.34 ($\pm$0.59)\\
 CL2DC$_{AAAI 2026}$ & 87.27 ($\pm$0.63) & 5.67 ($\pm$6.41) & 76.28 ($\pm$0.45) & 3.66 ($\pm$1.84) &94.68 ($\pm$0.45) & 0.92 ($\pm$0.24) & 81.61 ($\pm$0.62) & 2.78 ($\pm$0.98)\\
 \textbf{CalibHAI (Ours)}  & $\textbf{88.02}$ ($\pm$0.72) & $\textbf{2.13}$ ($\pm$0.47) & $\textbf{79.19}$ ($\pm$0.47) & $\textbf{1.58}$ ($\pm$0.35) 
 & $\textbf{96.11}$ ($\pm$0.31) & $\textbf{0.55}$ ($\pm$0.19) & $\textbf{82.43}$ ($\pm$0.84) & $\textbf{2.15}$ ($\pm$0.32)\\
\midrule
 w/o Uncertainty Enhancement& 87.72 ($\pm$0.15) & 5.14 ($\pm$0.79) & 77.92 ($\pm$0.36) & 3.26 ($\pm$0.68) & 95.96 ($\pm$0.33) & 1.52 ($\pm$0.24) &81.74 ($\pm$0.75) & 5.62 ($\pm$0.59)\\
 w/o Adaptive Calibration & 88.02 ($\pm$0.72) & 4.67 ($\pm$0.85) & 79.19 ($\pm$0.47) & 6.00 ($\pm$0.60) &96.11 ($\pm$0.31) & 0.59 ($\pm$0.17) &82.43 ($\pm$0.84) & 4.97 ($\pm$0.78)\\

 \bottomrule
\end{tabular}
\end{adjustbox}
\caption{Classification accuracy and ECE on the MiceBone, CIFAR-100N, CIFAR-10N, and GoEmotions datasets.}
\label{tab:other_4datasets_results}
\end{table*}

\noindent \textbf{Implementation Details.}
We implement CalibHAI in PyTorch and conduct all experiments on a single NVIDIA GeForce RTX 4090 GPU.
For ImageNet-16H, following \cite{steyvers2022bayesian}, we use five pretrained image classifiers: AlexNet~\cite{krizhevsky2012imagenet}, DenseNet161~\cite{huang2017densely}, GoogLeNet~\cite{szegedy2015going}, ResNet152~\cite{he2016deep}, and VGG-19~\cite{simonyan2015very}.
For MiceBone, CIFAR-100N, and CIFAR-10N, following \cite{wei2022learning}, we use ResNet18~\cite{he2016deep} as the AI model.
For GoEmotions, following \cite{cresswell2024conformal}, we use RoBERTa-Base~\cite{liu2019roberta} as the AI model.
For CH-SIMS, we use ALMT~\cite{zhang2023learning}, a state-of-the-art Transformer-based model, as the AI model. 
Both the aggregation and calibration modules are implemented as two-layer fully connected networks with a ReLU activation between layers.
Across experiments, we report results over five random seeds, with each dataset split into training, validation, and test sets per seed.
All training is conducted exclusively on the training set in two stages: we first train the aggregation module for 300 epochs using AdamW with a learning rate of 0.001, and then train the calibration module for 20 epochs using AdamW with a learning rate of 0.0003.

\subsection{Overall Performance}

Tables~\ref{tab:imagenet16h_results}, \ref{tab:other_4datasets_results}, and \ref{tab:mm_results} report classification accuracy and ECE for CalibHAI and the baselines across all benchmark datasets.
Overall, CalibHAI consistently achieves the best performance in both accuracy and confidence calibration.

\noindent\textbf{ImageNet-16H.}
Table~\ref{tab:imagenet16h_results} shows that CalibHAI outperforms all baselines on ImageNet-16H across all four phase-noise settings.
Compared with the strongest baseline in accuracy, CalibHAI improves accuracy by 4.9\%, 2.0\%, 1.3\%, and 0.8\% for $\omega=125$, $110$, $95$, and $80$, respectively.
Compared with the best-calibrated baseline, CalibHAI reduces ECE by 11.6\%, 15.6\%, 11.3\%, and 9.9\%, respectively.
These results show that, across varying levels of task difficulty, CalibHAI produces human--AI joint predictions that are both more accurate and better calibrated than those of the strongest baselines.
In particular, CalibHAI achieves the largest accuracy improvement at the highest level of task difficulty.

\noindent \textbf{MiceBone, CIFAR-100N, CIFAR-10N, and GoEmotions.}
Table~\ref{tab:other_4datasets_results} shows that CalibHAI also performs best on MiceBone, CIFAR-100N, CIFAR-10N, and GoEmotions.
Specifically, CalibHAI achieves the highest accuracy and lowest ECE across all four datasets, reducing ECE by 17.4\%, 54.2\%, 40.2\%, and 22.7\%, respectively, compared with the best-calibrated baseline.
In contrast, some existing aggregation methods achieve relatively high accuracy but suffer from substantially worse calibration.
For example, ActiveHAI obtains the second-best accuracy on these datasets, but its ECE is much higher than that of CalibHAI.

\begin{figure}[!t]
    \centering
    \large
    \begin{adjustbox}{max width=\linewidth}
    \subfloat[Human \#1]{
        \label{fig:ablation_lambda}
        \includegraphics[width=0.33\linewidth]{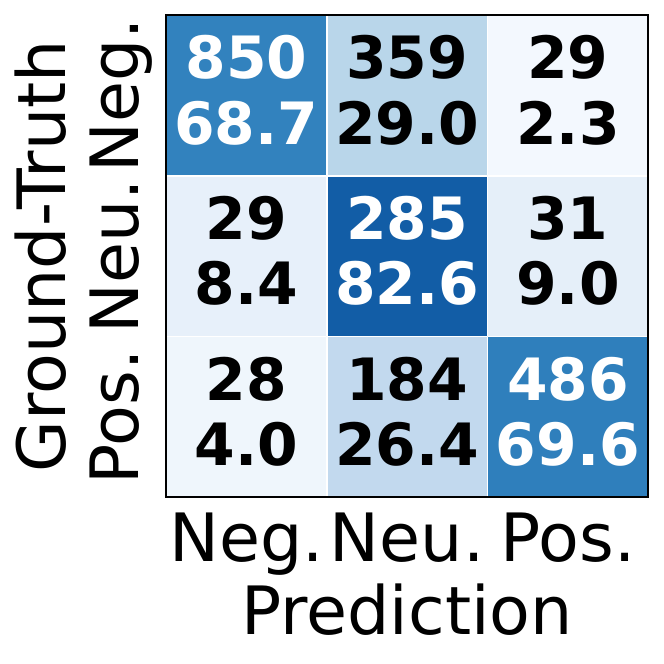}
    }
    \subfloat[Human \#2]{
        \label{fig:chaoyang2u}
        \includegraphics[width=0.33\linewidth]{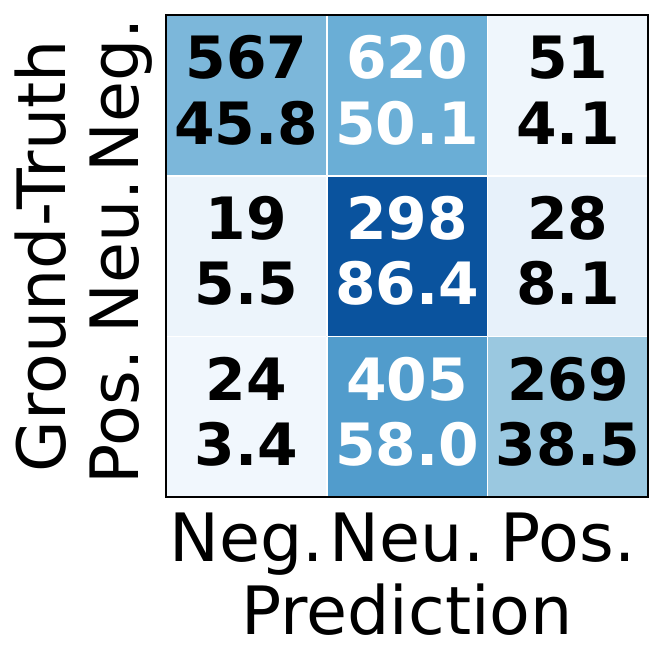}
    }
    \subfloat[Human \#3]{
        \label{fig:increase_experts_cifair}
        \includegraphics[width=0.33\linewidth]{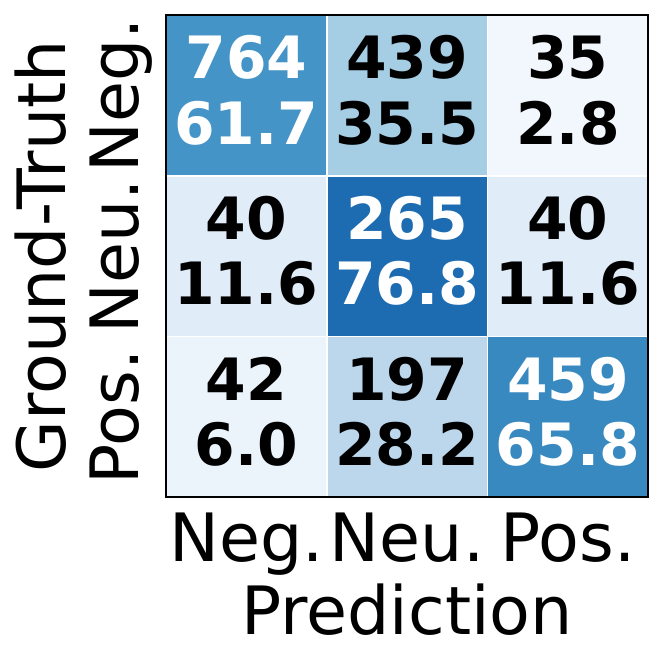}
    }
    \end{adjustbox}
    \caption{Visualization of human predictions on CH-SIMS.}
    \label{fig:confusion_visualization}

    \end{figure}

\begin{figure*}[!t]
    \centering
    \begin{adjustbox}{max width=0.95\linewidth}
        \subfloat[Calibration comparison]{
            \label{fig:calibration_methods}
            \includegraphics[width=0.32\linewidth]{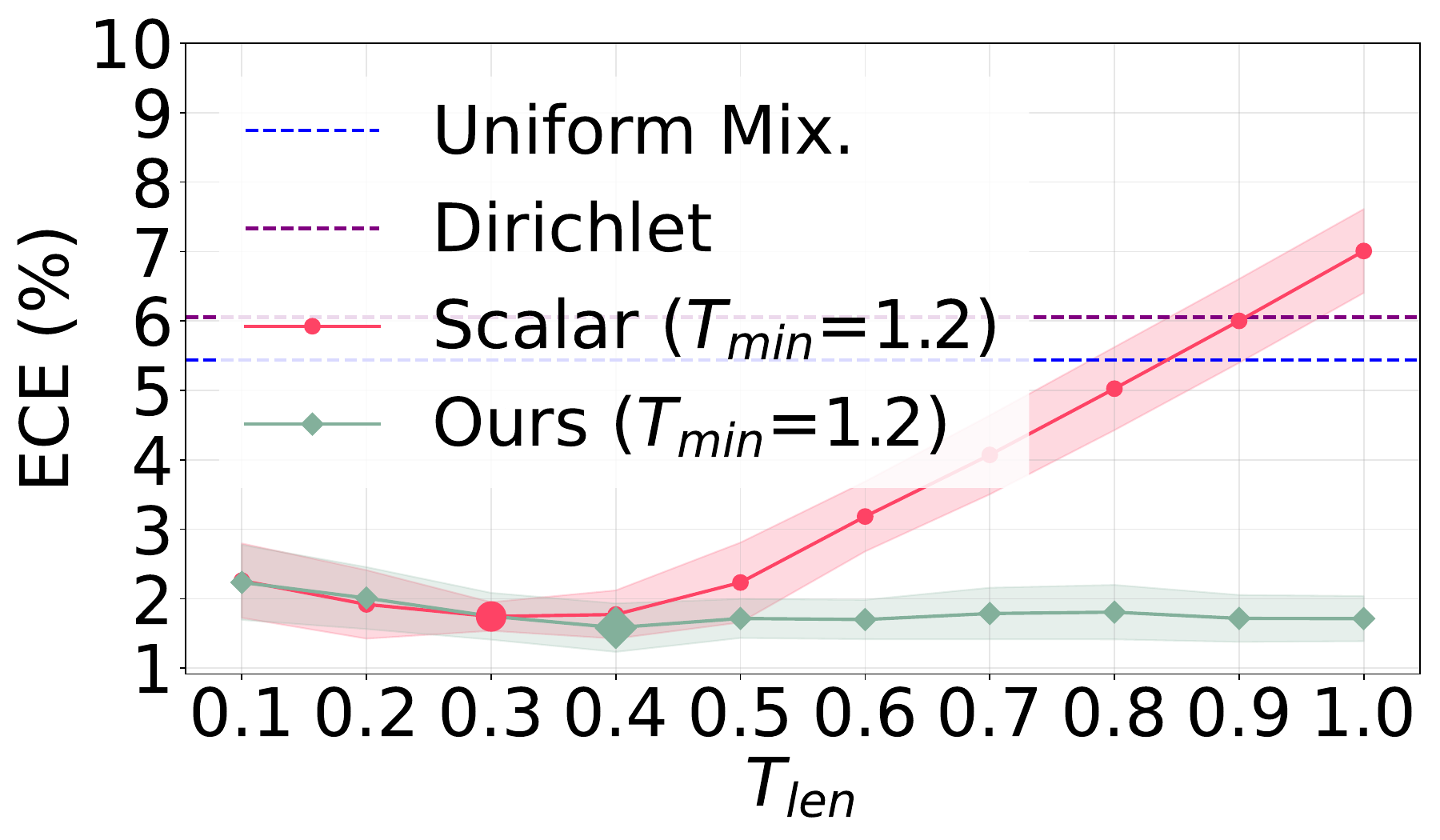}
        }
        \subfloat[Sensitivity to $T_{\min}$]{
            \label{fig:sensitivity_tmin}
            \includegraphics[width=0.32\linewidth]{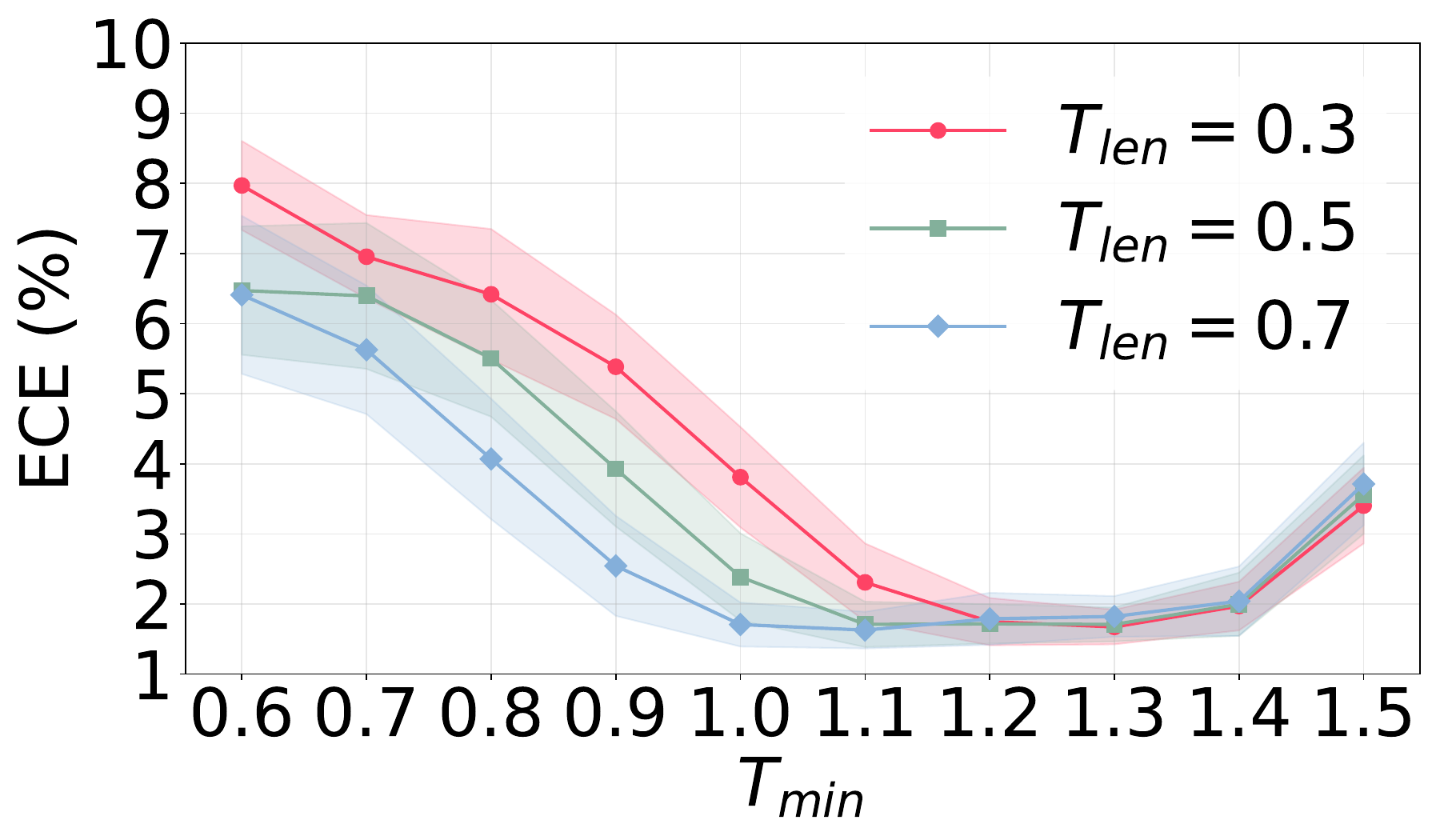}
        }
        \subfloat[Sensitivity to $T_{\mathrm{len}}$]{
            \label{fig:sensitivity_tlen}
            \includegraphics[width=0.32\linewidth]{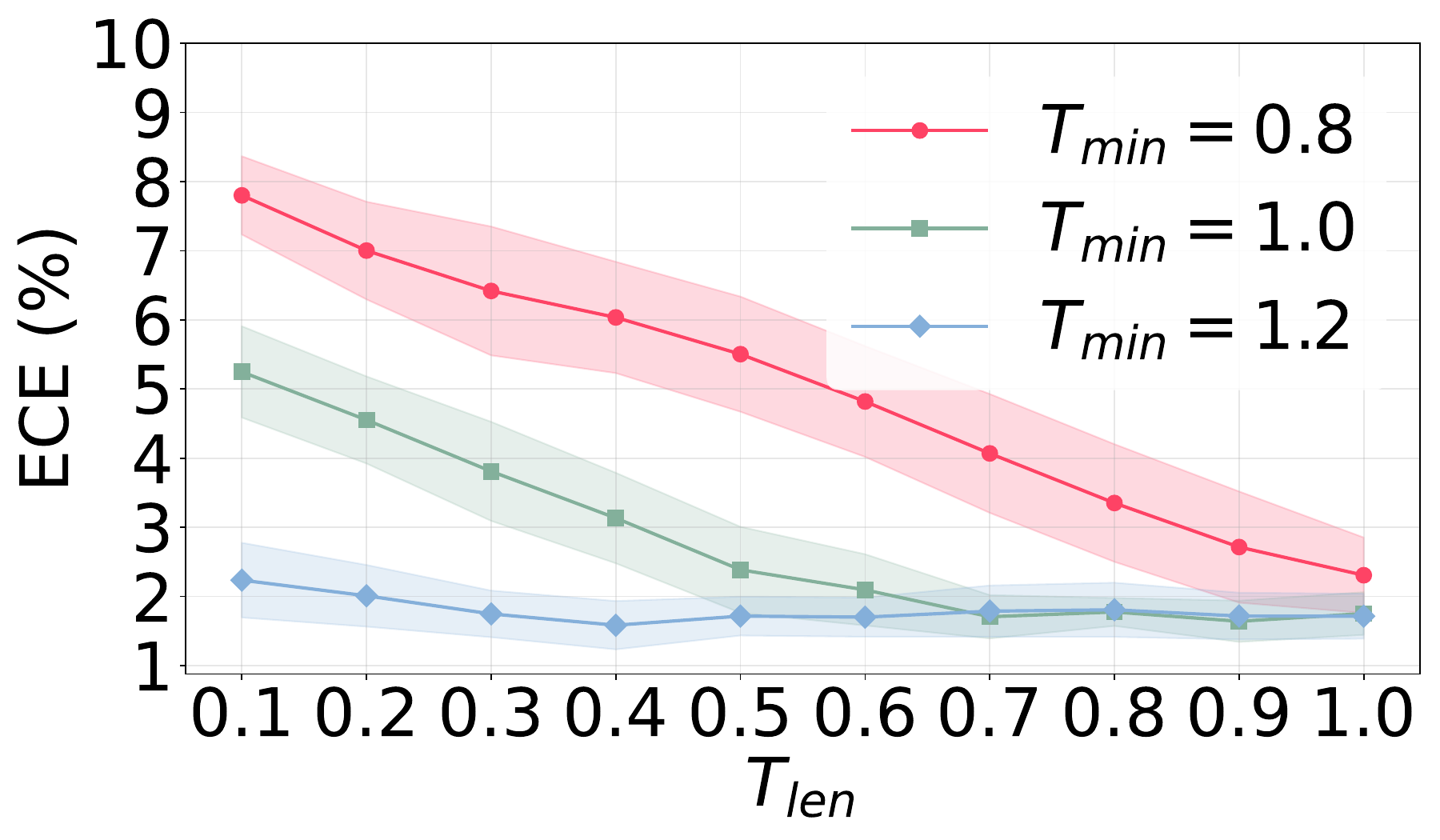}
        }
    \end{adjustbox}
    \caption{Comparison of calibration methods and sensitivity to $T_{\min}$ and $T_{\mathrm{len}}$ on CIFAR-100N.}
    \label{fig:ablation_cal}
\end{figure*}

\noindent\textbf{CH-SIMS.}
Human annotators may differ in both accuracy and class-specific prediction biases, but existing datasets rarely provide multiple human predictions for every sample.
To evaluate robustness to such heterogeneity, we recruited three volunteers to annotate all 2,281 video clips in CH-SIMS.
Figure~\ref{fig:confusion_visualization} shows substantial differences in their prediction patterns, with Human~\#2 exhibiting a strong preference for the neutral class.
Despite these differences, Table~\ref{tab:mm_results} shows that CalibHAI consistently outperforms all baselines for each annotator in terms of both accuracy and ECE.
These results demonstrate that CalibHAI is robust to annotator-specific reliability and class biases.
By modeling category-level human uncertainty and adaptively aggregating and calibrating the joint predictions, CalibHAI achieves accurate and well-calibrated performance across heterogeneous annotators.

\begin{table}[!t]
\centering
\large
\begin{adjustbox}{max width=1.0\linewidth}
\begin{tabular}{lcccccc}
\toprule
\multirow{2}{*}{Method}  & \multicolumn{2}{c}{Human \#1} & \multicolumn{2}{c}{Human \#2} & \multicolumn{2}{c}{Human \#3}\\
\cmidrule(l){2-3}\cmidrule(l){4-5}\cmidrule(l){6-7}
 & Acc (\%)& ECE (\%) & Acc (\%) & ECE (\%) & Acc (\%)  & ECE (\%) \\

\midrule
 Human & 71.63 & --- & 51.30 & --- & 66.09 & --- \\
 AI & 67.17 & --- & 67.17 & --- & 67.17 & --- \\
 \midrule
 \multicolumn{7}{l}{\it{Human-AI Delegation}} \\
 OVA & 72.39 & --- & 67.17 & --- & 68.42 & --- \\
 A-SM & 71.63 & --- & 68.10 & --- & 70.49 & --- \\
 DCE & 72.07 & ---  & 67.17 & --- & 69.46 & --- \\
 \midrule
 \multicolumn{7}{l}{\it{Human-AI Aggregation}} \\

 P+L & 75.71 & 5.18 & 68.26 & 9.28 & 74.18 & 6.55\\

 C\&E-Team & 71.63 & 9.99 & 58.91 & 12.52 & 66.09 & 13.79\\
 LECODU & 75.92 & 14.80 & 70.00 & 17.90 & 74.78 & 17.18 \\
 ActiveHAI & 77.01 & 10.97 & 71.68 & 13.68 & 75.43 & 13.53 \\
 CL2DC & 76.09 & 14.01 & 70.27 & 8.79 & 75.11 & 13.71 \\
 \textbf{Ours}  & $\textbf{77.66}$ & $\textbf{4.90}$ & $\textbf{72.17}$ & $\textbf{6.04}$  
 & $\textbf{76.25}$ & $\textbf{5.96}$  \\
\midrule
 w/o U.E.& 77.01 & 6.74 & 72.01 & 10.10 & 76.07 & 9.93 \\
 w/o A.C. & 77.66 & 5.65 & 72.17 & 7.54 & 76.25 & 6.34 \\

 \bottomrule
\end{tabular}
\end{adjustbox}
\caption{Accuracy and ECE on the CH-SIMS dataset.}
\label{tab:mm_results}
\end{table}

\subsection{Ablation Studies}

\noindent \textbf{Uncertainty Enhancement.}
CalibHAI integrates the human uncertainty distribution with the AI predictive distribution and sample features.
To evaluate the contribution of uncertainty enhancement, we replace the human uncertainty distribution with a one-hot encoding of the human hard label.
As shown in Tables~\ref{tab:imagenet16h_results}, \ref{tab:other_4datasets_results}, and~\ref{tab:mm_results}, this replacement consistently degrades both accuracy and calibration across all six datasets.
For example, on ImageNet-16H with $\omega=125$, accuracy decreases from 74.98\% to 70.77\%, while ECE increases from 6.61\% to 8.81\%.
These results demonstrate that explicitly modeling category-level human uncertainty is essential for accurate and well-calibrated human--AI aggregation.

\noindent\textbf{Adaptive Calibration.}
We next evaluate the contribution of adaptive calibration.
As shown in Tables~\ref{tab:imagenet16h_results}, \ref{tab:other_4datasets_results}, and~\ref{tab:mm_results}, removing adaptive calibration consistently worsens calibration across all datasets.
For example, on CIFAR-100N, ECE increases from 1.58\% to 6.00\%.
Moreover, Figure~\ref{fig:calibration_methods} shows that Uniform Mixture and Dirichlet calibration yield relatively high ECE.
Although scalar temperature scaling achieves an ECE only 10.2\% higher than that of our adaptive calibration method at its optimal setting, it is highly sensitive to the temperature range.
In contrast, our adaptive method maintains consistently low ECE across different settings, demonstrating robust calibration of human--AI joint predictions.

\noindent\textbf{Sensitivity to the Temperature Range.}
Figures~\ref{fig:sensitivity_tmin} and~\ref{fig:sensitivity_tlen} further analyze the effects of the temperature lower bound \(T_{\min}\) and range length \(T_{\mathrm{len}}\).
As \(T_{\min}\) increases, ECE first decreases and then increases, reaching relatively low values when \(T_{\min}\) is between \(1.0\) and \(1.4\).
This suggests that an appropriate lower bound is necessary to avoid excessive confidence adjustment.
Meanwhile, ECE generally decreases as \(T_{\mathrm{len}}\) increases, indicating that a wider temperature range enables the calibration module to better adapt to instance-level variations.
Overall, these results demonstrate the robustness and effectiveness of the proposed adaptive calibration. 

\begin{table}[!t]
\centering
\small
\begin{adjustbox}{max width=\linewidth}
\begin{tabular}{lccccccc}
\toprule
\multirow{2}{*}{ID} & \multirow{2}{*}{GT} & \multirow{2}{*}{Human} & \multirow{2}{*}{AI} & \multicolumn{2}{c}{ActiveHAI} & \multicolumn{2}{c}{CalibHAI} \\
\cmidrule(lr){5-6}
\cmidrule(lr){7-8}
& & & & Pred. & Conf. & Pred. & Conf. \\
\midrule
1 & Positive & Positive & Positive & Positive & 0.94 & Positive & 0.98 \\
2 & Positive & Neutral & Positive & Positive & 0.81 & Positive & 0.68 \\
3 & Negative & Neutral & Positive & Positive & 0.78 & Neutral & 0.54 \\
\bottomrule
\end{tabular}
\end{adjustbox}
\caption{Case study on representative CH-SIMS samples.}
\label{tab:case_study}
\end{table}

\subsection{Case Study}
Table~\ref{tab:case_study} presents three representative CH-SIMS examples annotated by Human~\#2.
For ID~1, the human and AI predict correctly, and CalibHAI assigns higher confidence than ActiveHAI, reflecting consistent evidence.
For ID~2, the human and AI predictions disagree, although AI is correct.
CalibHAI retains the correct prediction but assigns lower confidence, reflecting greater uncertainty.
For ID~3, the human and AI predictions conflict, and neither method predicts correctly.
However, CalibHAI assigns substantially lower confidence than ActiveHAI, avoiding an overconfident error.
These results show that CalibHAI provides reliable confidence estimates across various human--AI decision scenarios.

\section{Conclusion}
In this paper, we propose CalibHAI, a calibrated human--AI collaborative classification framework.
CalibHAI models human category uncertainty with smoothed label distributions, aggregates them with AI probabilistic predictions, and applies instance-dependent temperature scaling for adaptive calibration.
Experiments on six visual, textual, and multimodal benchmarks show that CalibHAI consistently improves both accuracy and expected calibration error over existing human-AI collaboration methods.

\section*{Acknowledgments}
This work was supported in part by the National Key R\&D Program of China (No. 2024YFB4505502), and the National Natural Science Foundation of China (No.62372381).

\bibliography{aaai2027}


\end{document}